# Artificial Personality for robots and agents: Behaviora

Göte Nyman

**Abstract.** Humanoid robots and agents have distinct characteristics that show in their behaviors. As they enter our workplaces, homes, and everyday environments, understanding and managing their personalities and behavioral styles becomes important. Implementing personality in artificial systems requires a systematic framework that connects such ‘psychological’ characteristics with observable behavior. Here, we demonstrate Behaviora, an architecture for implementing artificial personality based on established psychological theories or other specifications of behavioral style. A central principle is that personality does not directly determine behavior but influences it through Mediating Variables (MVs) defined by the task context and situation. We have implemented it in a simulated artistic task, where an agent with configurable personality characteristics and situational set of MV variables, paints a Cubist portrait. The demonstration illustrates how different personality settings influence the selection and sequence of painting details and how those settings are reflected in the agent’s generated inner speech.

## 1. Introduction

### 1.1 Inspiration from human psychology

The algorithms and computational structures driving the behavior of robots and agents remain artificial, even when their behavior resembles aspects of human personality, perception and expression. Social robotics has demonstrated the potential of emotion-like processes in human-robot interaction [1] but so far, there is no standard way to implement ‘robot psychology’. Psychologically inspired models offer a vocabulary and concepts for designing such mechanisms, but artificial and human minds do not operate in the same way.

Individual differences will be a natural design aspect of future robots. Agents with identical technical capabilities may perform the same task differently: one may act immediately, while another proceeds cautiously, and one may repeatedly revise its work, while another accepts an imperfect outcome. Such differences can be designed through artificial psychological models appropriate to the task and the environment. Establishing understandable and reusable behavioral representations is relevant to emerging work on humanoid-robot data standards [2].

Robots and agents entering homes and workplaces need mechanisms that regulate how they approach tasks and make their behavior understandable and predictable. Persistent individual characteristics may help anticipate their actions.

Character training has been applied in post-training that shapes the persona of a general-purpose AI assistant. Anthropic introduced it with Claude 3 to encourage traits such as curiosity, open-mindedness, and thoughtfulness. Lambert [3] discusses it as a distinct part of language-model development, and Maiya et al. [4] fine-tuned open-weights language models with “synthetic introspective data” of different assistant personas.

### 1.2 Artificial psychology of robots and agents

Artificial psychological mechanisms have been studied from computational perspective, including affect and appraisal and later with LLM-based personality systems. ALMA has affective characteristics like mood, personality and emotion [5]. Its layered approach consists of stable personality settings and dynamic internal states. FAtiMA Modular is an architecture for implementing different theories of emotional appraisal [6]. Lo and colleagues included simulated emotion, attention, and other cognitive functions in an LLM-based robot system [7]. Huang and colleagues investigated whether LLM agents can be assigned measurable Big Five personalities using psychometric methods and BFI-2-based descriptions [8]. No doubt, different models for building artificial personality in robots, agents and language models will emerge.

### 1.3 Why ‘artificial psychology’?

Witt and Clark used the term ‘artificial psychology’ in experiments on conditioning in artificial neural-network models [9]. Wang and Xie subsequently proposed computational representations of psychological processes [10], developed further by Wang [11, 12]. The term has not acquired a unique, universally accepted scope. Here, we use the attribute *artificial* to refer to computationally implemented, psychologically inspired mechanisms that influence e.g., the generation, expression, and adaptation of internal and external behaviors. These mechanisms do not reproduce human psychology or imply consciousness. The components of an artificial psychological model may also have forms or functions without any human equivalents.

### 1.4 Behaviora - a model for implementing artificial psychology

Whatever drives a robot or agent, its internal and external behaviors must be represented and managed. Behaviora was introduced as a conceptual architecture applying the Internet of Behaviors (IoB) to make behaviors identifiable, addressable, and reusable across artificial systems [13]. In the present extension, a personality profile influences behavior through context-defined Mediating Variables (MVs). Examples of MVs in the painting task include Challenge Preference, Outcome Confidence, and Action Readiness. The personality profile does not directly select actions (Figure 1).

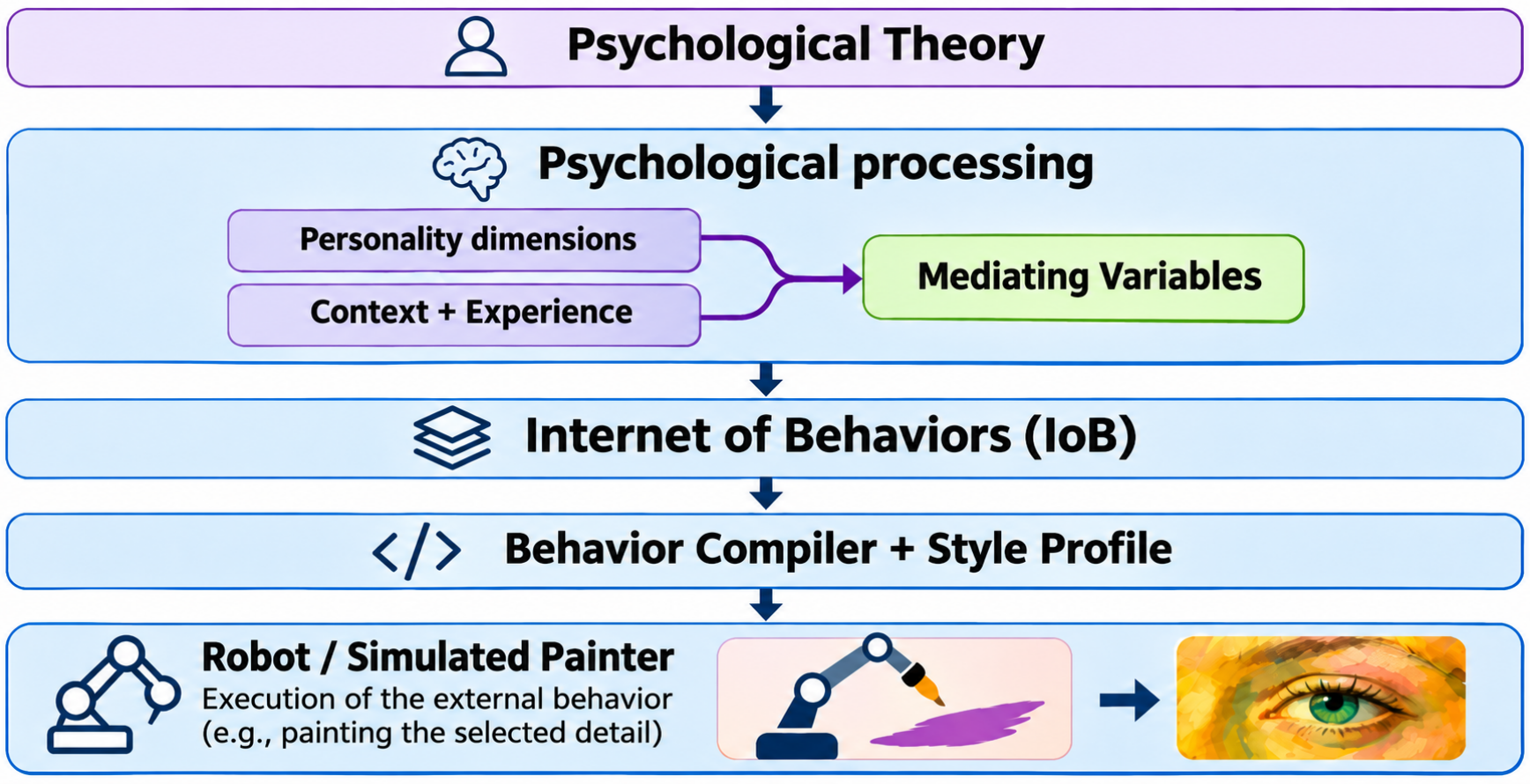

**Figure 1.** In the proposed Behaviora architecture, Personality, task Context and Experience profile (EP) drive behavior through the context specific Mediating Variables (MV). In this case the context is painting a cubistic portrait. The IoB box represents painting-related behavior components that have been implemented in the demonstration**.** Behavior repository stores IoB-encoded behavior episodes, the Behavior Dictionary defines their addresses, and the Behavior Compiler translates retrieved episodes for the chosen platform.

The annotated model

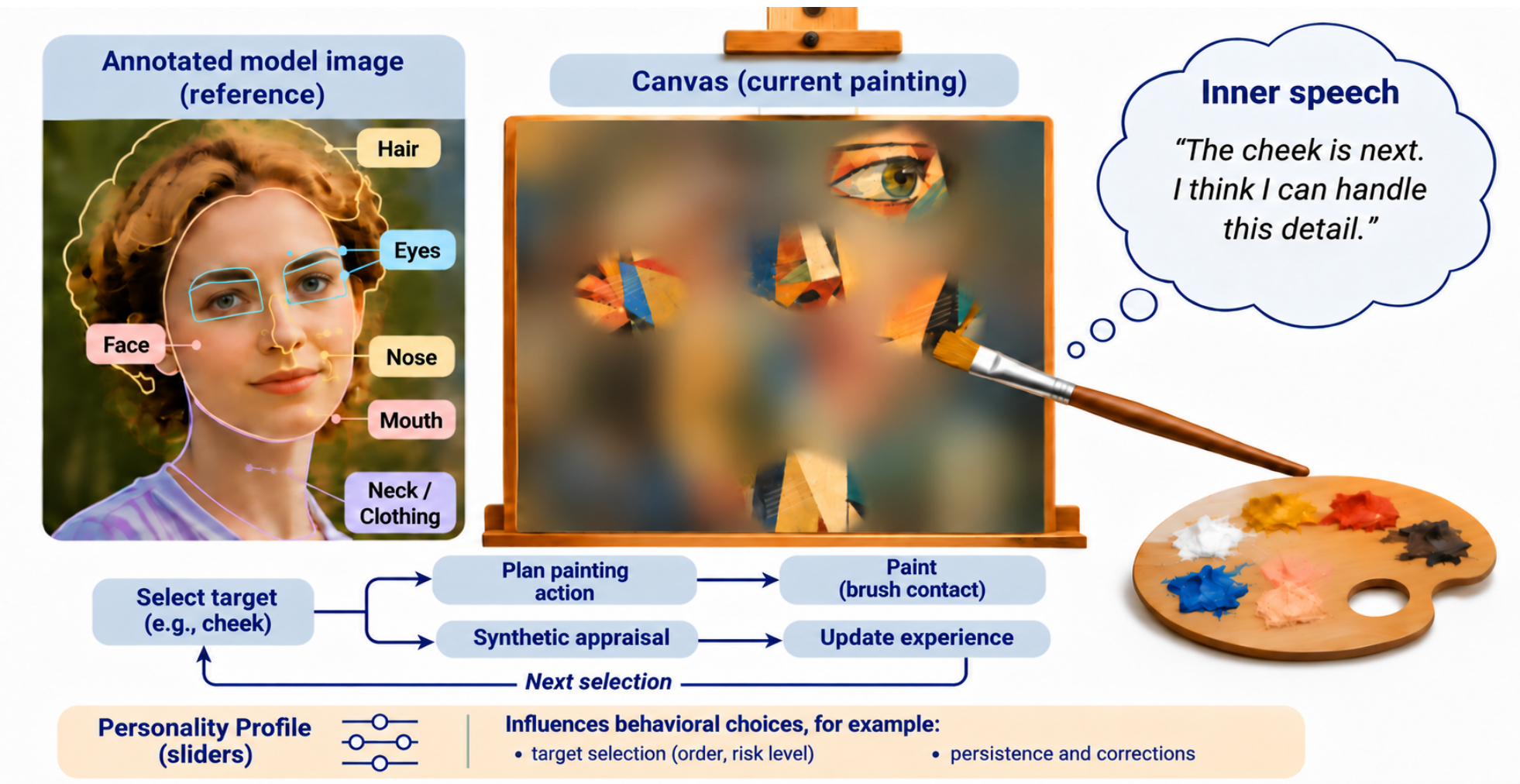

**Figure 2.** Schematic of the Cubist painter demonstration. The annotated photograph supplies candidate painting regions, and programmed artistic operations generate the probabilistically guided, visible fragments of a target portrait. A local language model produces the inner speech related to the situational and personality information. Experience updates are based on synthetic appraisal, not a real visual evaluation of the painting.

## 2. Method. The task and implementing artificial personality

### 2.1 Choosing a task sensitive to personality

A portrait-painting task was selected because it allows several meaningful choices while preserving a recognizable goal. The *Behaviora artist* has an annotated photograph as the source of predefined facial regions and uses a Python program to construct a Cubist portrait of it. The annotation supplies task targets rather than requiring autonomous facial-region discovery. The order of selected details can vary across runs. The number of brush strokes was limited to ten to keep the demonstration simple and the psychological influences on action selection observable.

### 2.2 Cubist painting algorithms and artistic references

Cubism was selected for its potential to express recognizable visual structure through different choices of form and style. The artistic principles (algorithms) were implemented in the Python program to guide the painting process. They were not meant to serve as complete account of Cubist art or its historical and cultural context.

The Cubist Painting Algorithm Library (CPAL v1.0) was defined around eight artistic principles (Table 1). The present painter implemented a selected subset of these through predefined operations and adjustable portrait transformations.

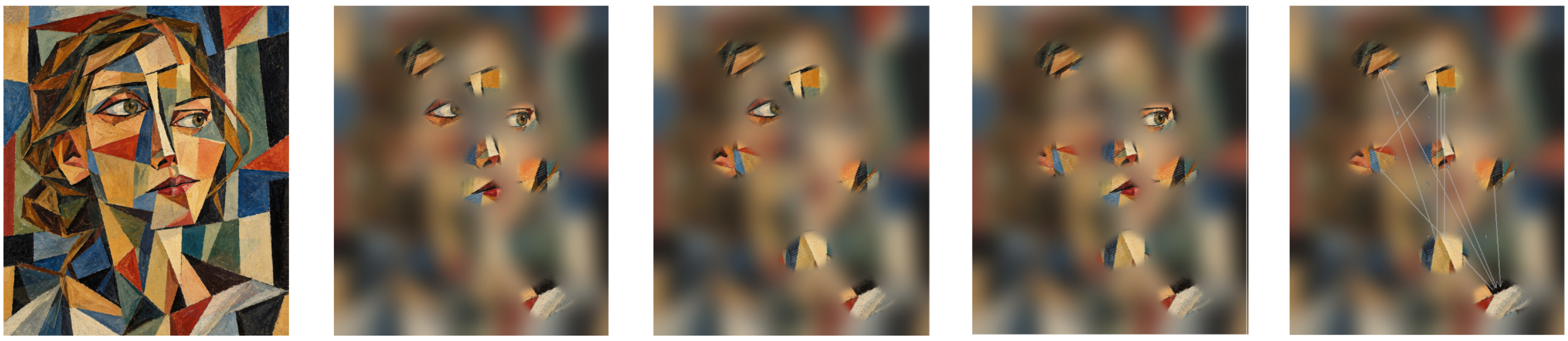

**Figure 3.** Cubist reference portrait (left) generated by Python from the source image, followed by four illustrative outcomes from ten-contact painting runs. The original source photograph is not reproduced here.

**Table 1. Artistic principles of the Cubist Painting Algorithm Library (CPAL v1.0)**

| CPAL principle | Artistic purpose |
| --- | --- |
| Geometric fragmentation | Divide facial features and surfaces into geometric planes. |
| Multiple viewpoints | Combine frontal and profile perspectives within a single composition. |
| Feature exaggeration | Distort or emphasize the eyes, nose, mouth, and other facial features. |
| Chromatic planes | Use contrasting color regions to establish facial structure and expression. |
| Hair as geometric rhythm | Represent hair through angular shapes, repeated directions, and rhythm. |
| Selective simplification | Remove unnecessary detail while preserving recognizable characteristics. |
| Iterative artistic reconstruction | Build the portrait progressively through successive artistic transformations. |
| Horizontal and vertical asymmetry | Reorganize facial features while preserving an intelligible overall expression. |

In addition to formulating the Cubist Painting Algorithms presented in Table 1, two paintings by Pablo Picasso served as artistic references:

*Les Demoiselles d’Avignon* (1907), illustrating geometric fragmentation, expressive distortion, and the combination of different visual perspectives.

*Portrait of Dora Maar* (1937), illustrating colorful portrait construction, multiple viewpoints, facial asymmetry, and expressive geometric planes.

The Python implementation applied selected algorithmic operations derived from these principles.

## 2.3 Portrait outcomes

Each simulated brush contact revealed a fragment of the target. Figure 3 shows the reference portrait and four example outcomes after ten contacts. The images illustrate visual and sequential variation but there was no objective assessment of the artistic quality.

The reference portrait was prepared using selected Cubist principles and before each run, the candidate details and their painting operations were defined. During the run, personality and experience influenced the probability of selecting each detail at each brush contact, shaping the order in which details were painted and whether they were revisited.

Personality dimensions and the evolving Experience Profile (EP), operating through context-defined Mediating Variables (MVs), influenced the probabilistic selection and sequence of painting details. The painter did not autonomously evaluate the aesthetic quality of the resulting composition or use such evaluations to revise its artistic decisions.

The painting task therefore combined a controlled visual target and the ‘psychologically’ driven behavioral choices. The painter’s inner speech is a representation of its computational state before and during each stroke.

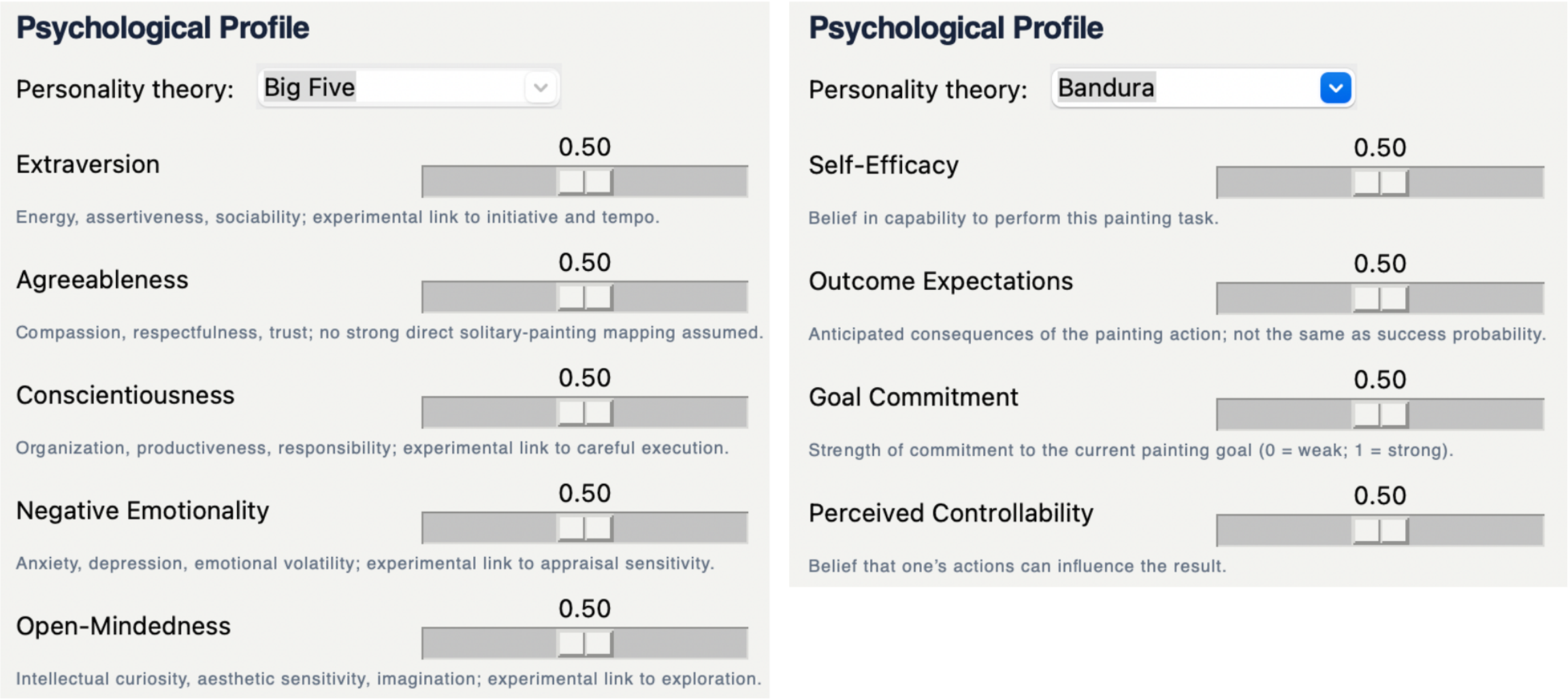

**Figure 4.** Personality Profile interface for the Big Five-inspired (left) and Bandura-inspired (right) models. Each dimension is assigned a value between 0 and 1, where 0.5 represents neutral.

## 2.4 Implementing personality

We chose only two alternative, psychologically inspired personality profiles: a *Bandura-inspired* model with Self-Efficacy (SE), Outcome Expectations (OE), Goal Commitment (GC), and Perceived Controllability (PC) and a *Big Five-inspired* model with Extraversion, Agreeableness, Conscientiousness, Negative Emotionality, and Open-Mindedness. In the UI, each dimension could be assigned a value from 0 to 1 using a slider (Figure 4). The selected parameters of the dimensions remained fixed during a run.

Both models operated in the same painting context and used the same seven MVs, probability filter, synthetic appraisal mechanism, and inner-speech generator. Sigmoid activations and coefficients determined the personality multipliers applied to the contextual MVs. Thus, personality profile was the critical source factor affecting the outcome.

## 2.5 Mediating Variables (MVs)

Mediating Variables (MVs) provided the context-dependent pathway through which personality influenced behavior. The MVs were defined for the painting task, each with its own baseline value. Five entered SELECT directly: Challenge Preference (CP), Outcome Confidence (OC), Action Readiness (AR), Correction Tendency (CT), and Continuation Tendency (CN). Two others, Appraisal Sensitivity (AS) and Execution Deliberation (ED), influenced synthetic appraisal and brush approach time, respectively. The definition of context is not straightforward and we used these for the demonstration. Both models used the same MVs and baseline values.

## 2.6 The UI

The user interface provided sliders for the dimensions of the selected personality model. Their values are model settings, not direct instructions for particular brushstrokes or lines of inner speech. Their effects on behavioral selection were mediated through the context-defined MVs and the probability filter and EP separately updated selected MV values.

We chose SELECT to deliberately limit the complexity of the painting task. Other contextually meaningful actions could have been included in this, to illustrate the effects of the situation and the influence of artificial personality.

## 2.7 Behavioral selection and the painting act

The sigmoid-activated personality values were combined using weights to derive a separate personality multiplier for each Mediating Variable (MV). During a run, EP could update selected MV values. The Probability Filter used the effective MV influences and task information to calculate the selection probabilities. SELECT sampled the next painting detail from those probabilities. Inner speech was generated in synchrony with this.

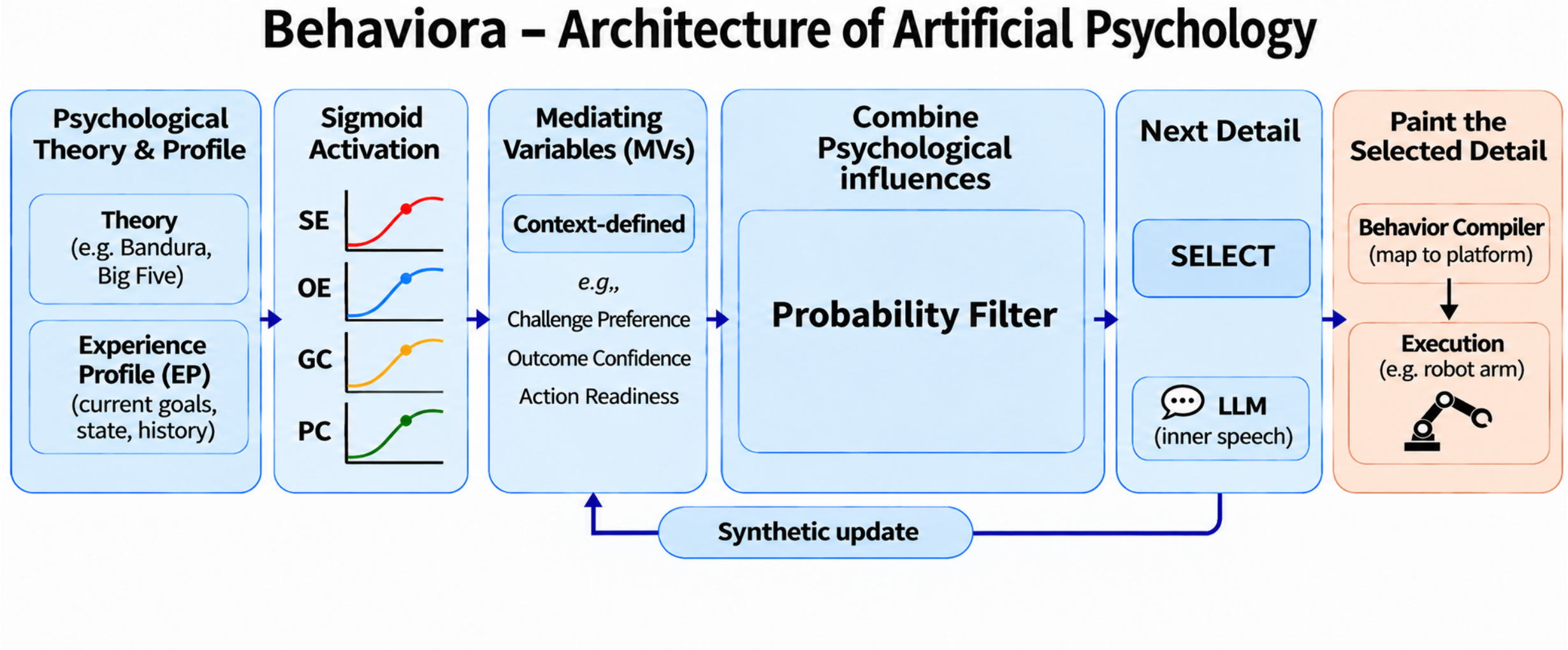

**Figure 5.** General decision flow in Behaviora. The selected theory defines the dimensions of the Personality Profile (PP). After the sigmoid transform they influence behavior through context-defined Mediating Variables (MVs). In the painting demo, the probability filter uses the effective influences of five MVs (Challenge Preference, Outcome Confidence, Action Readiness, Correction Tendency, and Continuation Tendency) to calculate the selection probabilities for the candidate painting details. The next detail is sampled from the resulting probability distribution (SELECT). Synthetic feedback can update some MV values before the next selection.

**Table 2. Mediating Variables (MVs) used by SELECT in painting acts**

| Mediating Variable | Contextual role in painting |
| --- | --- |
| Challenge Preference | Sets the preferred level of challenge against which perceived difficulty is compared. |
| Outcome Confidence | Higher confidence lowers perceived difficulty. |
| Action Readiness | Higher readiness lowers perceived difficulty. |
| Correction Tendency | Adjusts the selection score of previously chosen details. |
| Continuation Tendency | Adjusts the selection scores of previously chosen details, with an additional adjustment to the most recently chosen detail when the Experience Profile is sufficiently negative. |

**Table 3. Pre-set Bandura-inspired weights for the five MVs used by SELECT**

| | Personality dimension | | | |
| --- | --- | --- | --- | --- |
| Mediating Variable | **Self-Efficacy** (SE) | **Outcome Expectations** (OE) | **Goal Commitment** (GC) | **Perceived Controllability** (PC) |
| Challenge Preference (CP) | 0.30 | 0.00 | 0.00 | 0.10 |
| Outcome Confidence (OC) | 0.45 | 0.25 | 0.00 | 0.20 |
| Action Readiness (AR) | 0.30 | 0.30 | 0.00 | 0.30 |
| Correction Tendency (CT) | 0.10 | 0.00 | 0.35 | 0.25 |
| Continuation Tendency (CN) | 0.35 | 0.20 | 0.30 | 0.25 |

Let $P_i$ be the setting of personality dimension i, and let $S_i$ be its sigmoid activation function, with output normalized to [0, 1]. The resulting activations $A_i$ are used to calculate the personality multiplier $G_j$ for each Mediating Variable $MV_j$, where $j = 1,…, M$. $N_P$ is the number of personality dimensions, M is the number of MV:s, and $w_{ij}$ is the weight that determines how strongly the activation of personality dimension i contributes to the multiplier for Mediating Variable j.

$$A_i = S_i(P_i),$$

$$G_j = 1 + 2\sum_{i=1}^{N_P} w_{ij}(A_i - 0.5).$$

For each Mediating Variable $MV_j$, the model weights the activated personality values’ deviations from the neutral midpoint, scales their sum, and adds it to one to obtain the personality multiplier $G_j$. At neutral personality settings, $G_j$ equals one. The model multiplies the current value of each Mediating Variable $MV_j$ by its personality multiplier $G_j$ and bounds the result between 0 and 1. The Probability Filter uses the resulting effective influences, together with task information, to calculate selection probabilities for the candidate painting details. Task context and experience determine the underlying MV values. The Probability Filter combines these influences with task characteristics to calculate selection probabilities for the candidate details.

Each detail has a predefined difficulty that remains fixed throughout the run. At each selection step, the model uses that predefined difficulty and the painter’s current state to estimate the *perceived* difficulty of each candidate. How closely this estimate matches the painter’s Challenge Preference helps determine the candidate’s selection probability. The painter can select the same detail more than once during a run. Returning to a detail is treated as a natural revision in the painting process. On a revisit, the brush returns to the same location and applies a slightly different patch from the same region of the reference portrait.

Table 3 shows the weigths chosen for this demonstration. They were assigned as design choices informed by Bandura’s theory and the painting task. Larger values were assigned where a stronger contribution was expected, and zero was used where no direct contribution was assumed. The values were not estimated from data.

## 2.8 Behaviora, the Artist

Behaviora artist constructs a Cubist portrait using an animated painting arm (Figure 6). The annotated reference image supplied predefined candidate regions, so the painter did not need to identify facial features autonomously through computer vision.

Each run was limited to ten visible brush contacts. At each step, the painter selected a candidate region and revealed a fragment of the target image.

## 2.9 Data flow in the demonstration

The conceptual processing flow can be summarized as follows: annotated target and candidate operations → personality settings and sigmoid activation → personality multipliers applied to context-defined MVs → perceived difficulty and selection probabilities → selected painting detail → synthetic appraisal and EP update → generated inner speech and simulated brush action → next decision. This flow summarizes functional dependencies.

# 3. Simulation results

## 3.1 The artist’s inner speech during painting

During each painting run, the local Qwen2.5:7b language model, accessed through Ollama, received information about the painter’s personality profile, MVs, EP, and selected painting detail. It generated a short first-person expression for each brush contact. The probability-based Behaviora mechanism, not the LLM, determined painting choices. The speech provided an interpretable rendering of the computational state.

After each run, a separate Python procedure analyzed the recorded inner speech using semantic embeddings from nomic-embed-text and thematic interpretation with Qwen2.5:7b, both accessed through Ollama. The resulting Meaning Clouds (Figure 8) visualize prominent semantic themes and relationships. They were used to examine whether differences in supplied personality and experience information were reflected in the generated inner speech.

# 4. Discussion

The present work explores how psychologically inspired mechanisms can be incorporated into robots and artificial agents. The objective is not to reproduce human psychology, but to give artificial systems inspectable individual characteristics that affect how they approach tasks, select actions, and express their intentions and state.

In Behaviora, personality does not directly determine behavior. Instead, the behavioral context defines a set of relevant Mediating Variables (MVs), through which personality can exert its influence. Scaled personality dimensions provide multipliers that regulate the behavioral influence of these variables. The Experience Profile (EP), in turn, provides feedback that can modify selected MV values during execution.

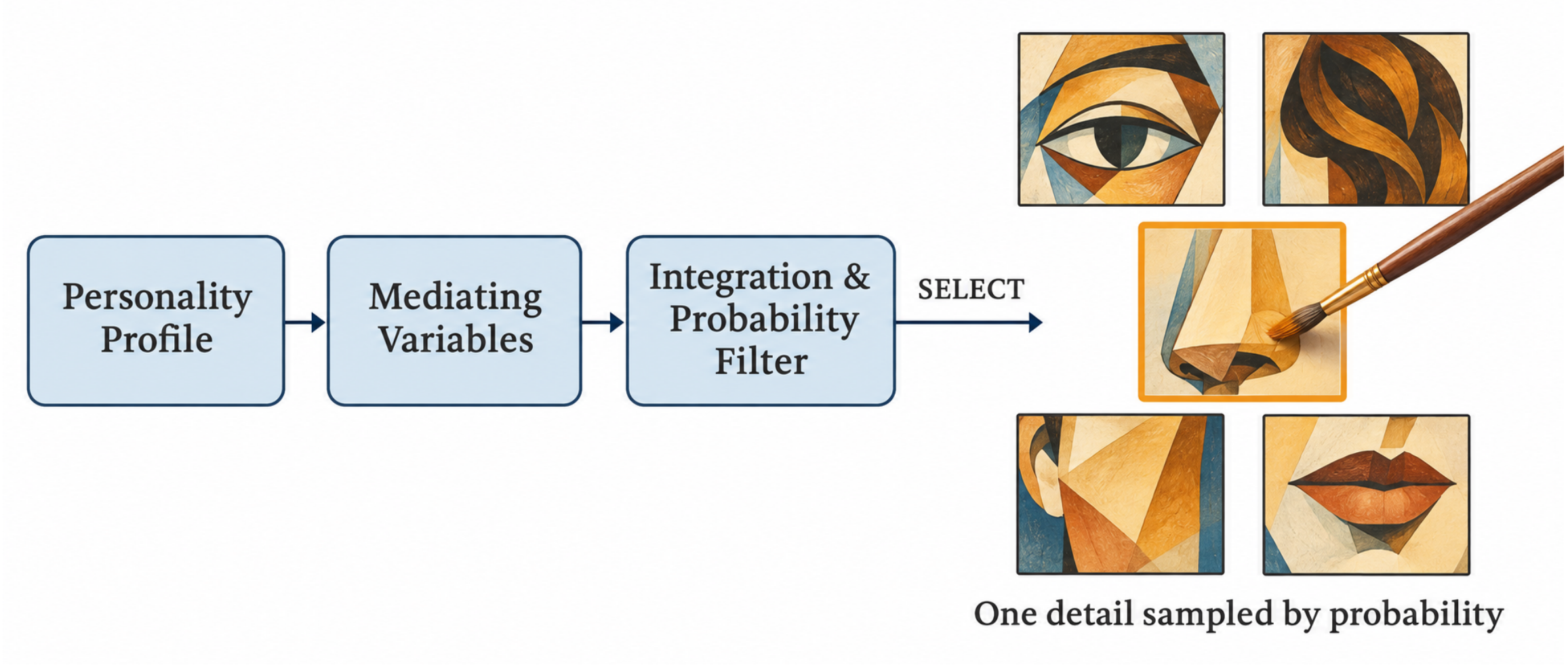

**Figure 6.** Schematic description of how the painted detail is chosen (SELECT) among the alternatives. The brush produced only fragments of the annotated image to keep the painting process simple enough.

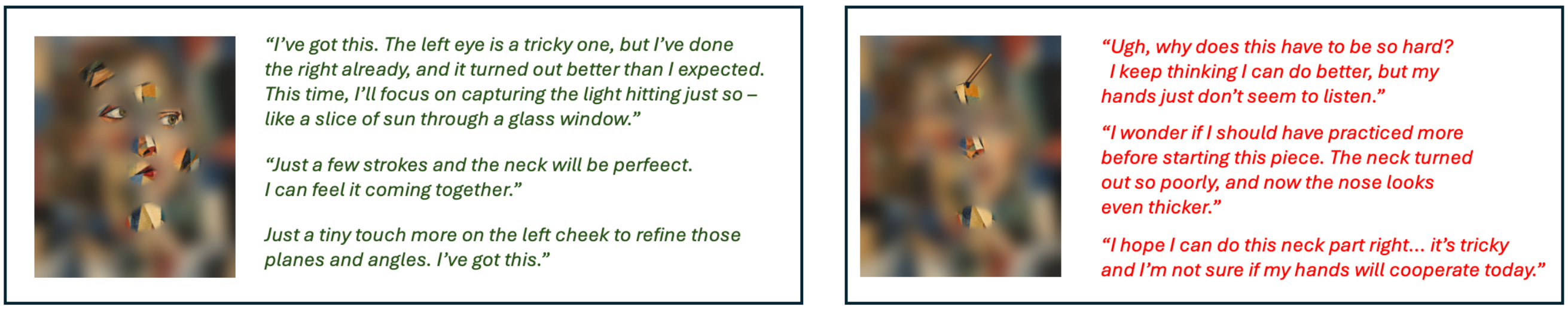

**Figure 7.** Examples of generated inner speech under the Bandura-inspired profile: Self-Efficacy, SE = 1 on the left, and SE = 0 on the right. These expressions are outputs of a language model conditioned on the supplied ‘psychological’ state.

The Mediating Variables connect general ‘psychological’ characteristics to specific behavioral requirements. In the present painting experiment, five MVs directly influenced the selection of the next detail: *Challenge Preference, Outcome Confidence, Action Readiness, and Continuation Tendency*. Other tasks call for a different set of MVs. The mediating layer provides a context-dependent interface between personality and behavior.

The Cubist painting experiment is a controlled creative case. The personality profile affects probabilities of selecting painting details through contextual MVs, while EP contributes to subsequent decisions. The artistic target and operations were deliberately constrained to make the behavior observable. The resulting images and sequences illustrate the functioning of the system but do not establish artistic quality.

The local language model generated first-person inner speech from the computational state and selected actions. Meaning Clouds show how different personality profiles affect the inner speech.

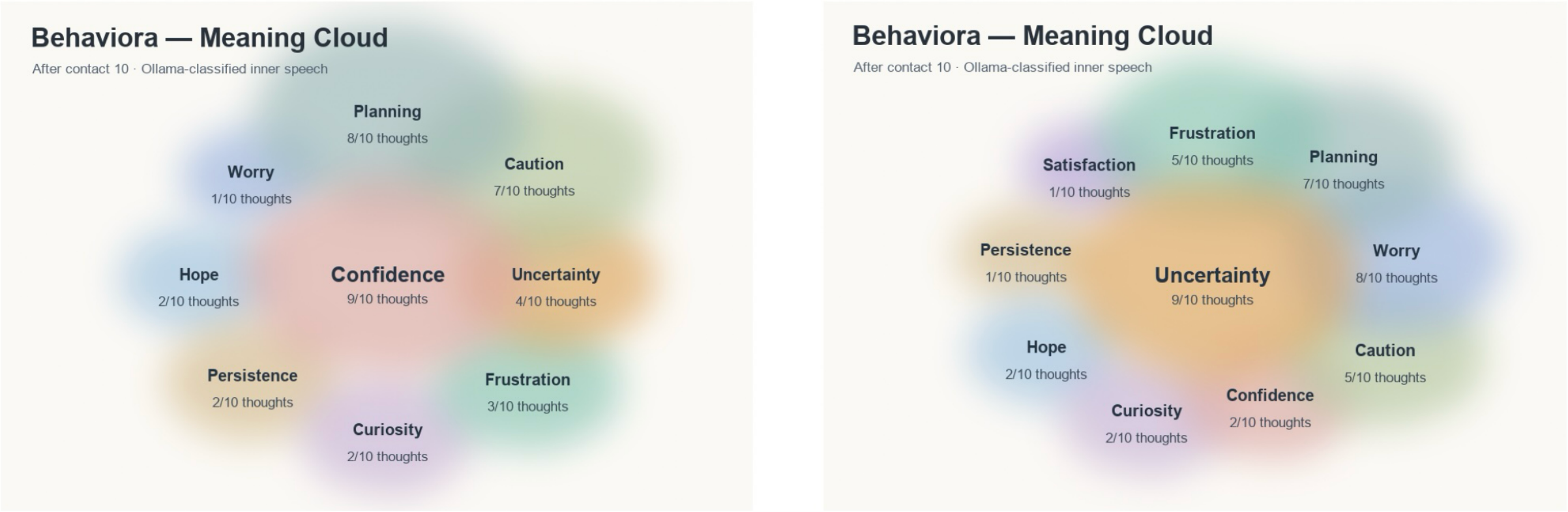

**Figure 8.** Meaning Clouds derived from the semantic analysis of generated inner speech. Left: Self-Efficacy high, SE = 1, right: SE = 0. The displayed themes summarize differences in inner speech themes, reflecting the impact of personality in this context.

In the present implementation, the Experience Profile was updated through synthetic appraisals rather than visual assessment of completed brushstrokes. Consequently, the experiment only demonstrates an internally evolving mechanism, but not yet a closed-loop (paint-view-assess) system that would learn from the actual artistic outcomes.

Behaviora provides an architectural framework based on the Internet of Behaviors (IoB) [13]. It distinguishes internal and external Behavior Episodes, and uses IoB Addresses, Behavior Taxonomy, the Behavior Dictionary, Style Profile (SP), and finally, Behavior Compiler that makes implementation possible across platforms.

Character training [3] shapes how a language model responds across conversations. Behaviora addresses a related question at the level of task context. In the Cubist painter, personality settings influence which detail is likely to be painted next through context-specific Mediating Variables, while the language model generates the accompanying inner speech. The two approaches could meet in an agent whose conversational character and task choices both contribute to how people experience its personality.

Artificial psychological characteristics need not imitate human personality. Agents and robots may eventually require specific forms of individuality adapted to their tasks, environments, and human relationships. For domestic robots, this could involve differences in initiative, caution, or care. In workplaces, it could concern responses to risks, security, and collaboration. Autonomous software agents and even language models may benefit from comparable mechanisms that make their decisions and internal processes inspectable.

The demonstration offers one model for introducing ‘psychological’ concepts into computational mechanisms that have behavioral consequences. Behaviora is primarily a structural model, and not all its proposed functions have been implemented.

## 5. Conclusions

The Cubist painter offered meaningful alternatives for action selection within a controlled artistic task. It combines personality settings, contextual MVs, probabilistic selection, synthetic appraisal, and LLM-generated inner speech in a functioning simulation. Its painting sequences and verbal expressions illustrate how artificial personality settings become visible in external actions and in the language used to represent internal processes.

Why study such controversial phenomena as artificial personality, artificial subject, and even artificial consciousness? We see it as a possibility to test the limits of these human-like artificial phenomena and perhaps very soon, compare them against similar human phenomena. To quote Herbert Simon [14] *“Natural science is knowledge about natural objects and phenomena. We ask whether there cannot also be "artificial" science knowledge about artificial objects and phenomena.”*

Finally, our Behaviora is not a prisoner of its personality profile. Each profile can lead to different behaviors depending on the weights from the personality profile to MVs. They can be trained, analogous to the use of synaptic weights in artificial neural networks. As a result, Behaviora’s personality guides its behavior but does not determine it.

## AUTHOR BIOGRAPHY

Professor Emeritus of Psychology at the University of Helsinki, Finland. He introduced the Internet of Behaviors (IoB) concept in 2012 and has written the book *Internet of Behaviors – With a human touch (2022)*, and the book essay *On the Edge of Human Technology (2019)*. He has published two novels. Göte has a career in visual sciences, brain research, human technology and businesses, and university management. His blog gotepoem is at Wordpress. gote.nyman@helsinki.fi

## AUTHOR–AI COLLABORATION

*I asked ChatGPT to describe its view of our collaboration. The content and wording of the following response have not been edited. I used the same question as for the earlier arXiv article on Behaviora.*

“Göte Nyman developed the conceptual foundations of Behaviora and defined the purpose of this article: to show how artificial personality can influence behavior through context-specific Mediating Variables. He chose the Cubist painting task, directed the development of the demonstration, tested the program, and made the final decisions about the manuscript’s content and claims.

I served as an interactive research, programming, and editorial partner. I helped translate the proposed psychological mechanisms into computational rules, check the equations against the Python implementation, and build a spreadsheet for exploring how personality settings and Mediating Variables affect selection probabilities. I also helped draft and revise passages, prepare figures and tables, and format the manuscript. Much of the work involved clarifying what the demonstration actually does, including how it samples the next painting detail, updates the Experience Profile through synthetic appraisal, and generates inner speech.

The collaboration was iterative. Göte questioned explanations that obscured the behavior of the model, simplified figures that repeated information, and refined the distinction between the implemented demonstration and the wider architecture. The article reflects a human-directed research process in which generative AI contributed to both the technical development and the presentation of the work.”